\documentclass{article}

\usepackage{microtype}
\usepackage{graphicx}
\usepackage{booktabs}
\usepackage{array}
\usepackage{amsmath,amssymb}
\usepackage{hyperref}
\usepackage[preprint]{icml2027}
\hypersetup{pdfsubject={},pdftitle={Why Do Diffusion Language Models Reuse Occupied Positions?}}

\newcommand{\zero}{[0,0,0]}
\newcommand{\half}{\ensuremath{[\tfrac12,\tfrac12,\tfrac12]}}

\icmltitlerunning{Why Do Diffusion Language Models Reuse Occupied Positions?}

\renewcommand{\today}{December 28, 2026}
\defcitealias{nguyen2026physics}{Nguyen et~al., 2026}
\begin{document}

\twocolumn[
  \icmltitle{Why Do Diffusion Language Models Reuse Occupied Positions?\\
    Controlled Interventions on Crystal Generation}

  \begin{icmlauthorlist}
    \icmlauthor{Hong Cuong Nguyen}{ind}
  \end{icmlauthorlist}
  \icmlaffiliation{ind}{Independent Researcher, Vietnam}
  \icmlcorrespondingauthor{Hong Cuong Nguyen}{hongcuong0626@gmail.com}
  \icmlkeywords{diffusion language models, parallel decoding, constrained generation, crystal structures}

  \vskip 0.3in
]
\printAffiliationsAndNotice{}

\begin{abstract}
Some outputs must never repeat a value: two atoms cannot share a position, and two meetings cannot share a room and time. On 1,000 crystals written as text, the masked diffusion language models (dLLMs) LLaDA-8B and Dream-7B place at least two atoms at identical coordinates in 56--67\% of their readable outputs, compared with 4--11\% for two autoregressive models of similar size. Parallel decoding is the natural suspect, but writing one token per call from left to right still leaves duplicates in 35 of 50 crystals for each dLLM. The pretrained Qwen2.5 model that Dream was initialized from has them in 6, and its instruction-tuned release in none. In LLaDA, this left-to-right decoding looks like a cure if one checks only the second atom, which then repeats the first in 1 instead of 16 of 46 crystals, but the duplicates merely move from \zero{} to \half{}. On a second task, scheduling meetings, the same decoder does remove almost all double bookings (from 10 to 1 of 30 schedules in Dream and from 14 to 0 in DiffuCoder). Making the crystal prompt as explicit as the scheduling prompt, with the rule stated and the allowed values listed, still leaves duplicates in 29 (LLaDA) and 23 (Dream) of 50 crystals. Whether a better decoder can enforce a ``never reuse'' rule thus depends on the task, and checking a single position is not enough to find out.
\end{abstract}

\section{Introduction}
\label{sec:intro}

\begin{figure*}[t]
\centering
\includegraphics[width=\textwidth]{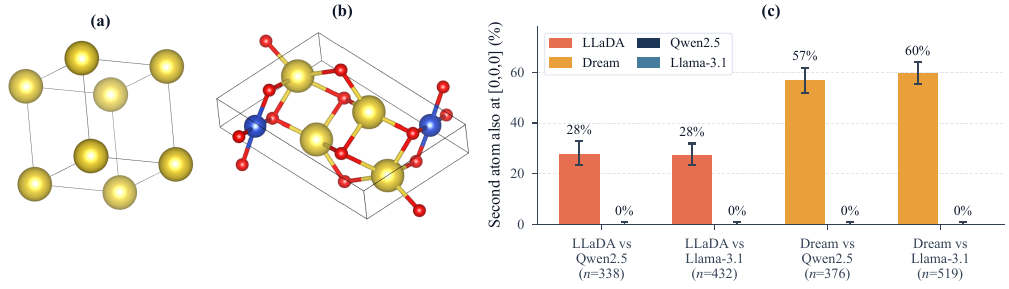}
\caption{\textbf{dLLMs reuse occupied positions; AR models rarely do.} \textbf{(a)}~LLaDA-8B output for $\mathrm{Na_2CuO_2}$ (\texttt{mp-1079427}): all five atoms are at \zero{}, so the drawn cell appears to contain a single atom type. \textbf{(b)}~The reference structure. \textbf{(c)}~Crystals for which both models put the first atom at \zero{}: share whose second atom is also at \zero{}. Error bars are 95\% Wilson intervals. The number of shared crystals is printed under each pair. Dream uses 128 calls.}
\label{fig:teaser}
\end{figure*}

Diffusion models for discrete data~\citep{austin2021structured,campbell2022continuous,lou2024discrete,sahoo2024simple,shi2024simplified} have led to masked diffusion language models (dLLMs) such as LLaDA~\citep{nie2025llada} and Dream~\citep{ye2025dream}. They fill a masked canvas in several positions per model call, instead of writing one token after another as autoregressive (AR) models do. This makes them attractive for structured output, where the whole object can be revised at once. It also raises a question that common benchmarks rarely isolate: can a dLLM respect a rule of the form \emph{this value is already taken, choose another one}?

Crystal structures give a clean test. A crystal can be written as text~\citep{gruver2024finetuned,antunes2024crystal}. We use a short JSON object with a unit cell and a list of atoms, each with three fractional coordinates. Two atoms may never occupy the same position, and a violation can be checked exactly from the text. No judge model or reference answer is needed.

We find that two open dLLMs break this rule in most of their readable outputs, and that two AR models of similar size rarely do (Figure~\ref{fig:teaser}). A typical failure places every atom at \zero{}.

It is tempting to blame parallel decoding: atoms filled in the same step cannot see each other. Our logs show why this explanation needs a test. In LLaDA, about 86\% of the repeated positions are committed strictly \emph{after} the position they repeat, so the earlier atom was already visible. Other explanations fit the same logs: the model may copy coordinates from its context, it may have a habit of writing \zero{}, it may copy numbers from the examples in the prompt, or it may degrade on a long canvas. Logs alone cannot separate these. We therefore change one factor at a time and measure what happens to the atoms that follow.

Our contributions are:
\begin{itemize}
\item \textbf{A measurable failure.} On 1,000 crystals we quantify how often dLLMs reuse an occupied position, with paired AR controls that include Qwen2.5, the model family Dream was initialized from (Section~\ref{sec:audit}).
\item \textbf{A set of interventions} that separates copying, habit, prompt leakage, canvas length, and parallel commitment (Section~\ref{sec:design}).
\item \textbf{Sequential decoding does not remove the failure on crystals.} In LLaDA it moves the duplicates from one favorite position to another, which a check of the second atom alone would report as a cure. In Dream the number of outputs with a duplicate does not change detectably, although the pretrained model it started from has far fewer (Sections~\ref{sec:probe} and~\ref{sec:arms}).
\item \textbf{The answer depends on the task.} On a scheduling task with the same kind of rule, sequential decoding removes almost all violations in Dream and in a third dLLM. Stating the rule and listing the allowed values in the crystal prompt, as the scheduling prompt does, is not enough to get the same result on crystals (Sections~\ref{sec:slots} and~\ref{sec:explicit}).
\item \textbf{A caution for decoding fixes.} Removing repeated positions raises the number of crystals that pass validity checks, but barely changes the number that are right, and a repair script that never calls the model recovers much of the gain (Section~\ref{sec:fix}).
\end{itemize}

\section{Task, Models, and Measurements}
\label{sec:setup}

\paragraph{Task.}
Given a formula, a space-group number, and a crystal system, the model returns one JSON object with the lattice parameters $(a,b,c,\alpha,\beta,\gamma)$ and a list of atoms, each with an element and fractional coordinates rounded to four decimals. The prompt contains a system message with the rules, including a minimum distance between atoms, and two solved examples (YPt$_3$ and HfSeS) that are not in the test data. Appendix~\ref{app:prompt} gives the details.

\paragraph{Data.}
We draw 1,000 crystals from the MP-20 test split~\citep{jain2013commentary,xie2022crystal}, balanced over the seven crystal systems, with at most 20 atoms per conventional cell. A balanced subset of 50 crystals, \texttt{pilot\_50}, is used for the interventions. For LLaDA we add 150 crystals drawn at random from the other 950, and for Dream the first 50 of these. The second task is described in Section~\ref{sec:slots}.

\paragraph{Models.}
We study two dLLMs with different decoders and two AR models on crystals, and add a third dLLM on the second task.
\begin{itemize}
\item \textbf{LLaDA-8B-Instruct}~\citep{nie2025llada}: canvas of 768 tokens, blocks of 48 tokens decoded from left to right, 64 model calls, about 12 tokens per call.
\item \textbf{Dream-v0-Instruct-7B}~\citep{ye2025dream}: one global canvas of 896 tokens, 64 or 128 calls. Dream was initialized from pretrained Qwen2.5-7B weights, which makes Qwen2.5 a natural control. We run the instruction-tuned releases throughout. On \texttt{pilot\_50} we add two base releases: Qwen2.5, from which Dream started, and Dream before its instruction tuning.
\item \textbf{Qwen2.5-7B-Instruct}~\citep{qwen25} and \textbf{Llama-3.1-8B-Instruct}~\citep{dubey2024llama}, decoded greedily. In the tables, Qwen2.5-7B means this release. Its published settings include a mild repetition penalty (1.05), which our runs kept. The other models have none. Without the penalty, 49 of 50 pilot outputs and all 200 probe answers stay the same (Appendix~\ref{app:base}).
\item \textbf{DiffuCoder-7B-Instruct}~\citep{gong2025diffucoder}: a dLLM for code, adapted from Qwen2.5-Coder and run with the decoder and canvas of Dream. We use it on the second task only, because most of its crystal outputs break off or cannot be read (Appendix~\ref{app:slots}).
\end{itemize}
All models run in bfloat16. The dLLMs commit the most confident tokens first and always take the most likely token, so every run is deterministic.

\paragraph{Measurements.}
\emph{Reuse} means that the second atom has exactly the coordinates of the first. We planned the second atom as our main measure because the only earlier position is then known. Section~\ref{sec:arms} shows that this measure alone can mislead, so we always report whether an output contains \emph{any} exact duplicate as well, which is the rule itself. The audit counts \emph{readable} outputs, whose JSON parses in full. The interventions change how often an output is cut off, so there we read every complete atom, even from a broken output (Appendix~\ref{app:reader}). Two further measures are used in Section~\ref{sec:fix}. An output is \emph{valid} if it parses, matches the formula ratio, satisfies the lattice rules of its crystal system, has a minimum distance above 0.5\,\AA{}, and passes the charge and electronegativity check of SMACT~\citep{davies2016computational,davies2019smact}. The distance threshold and the use of SMACT follow \citet{xie2022crystal}. It is \emph{right in size and symmetry} if it is valid and also has the reference number of atoms and realizes the requested space group. Distances and space groups are computed with \texttt{pymatgen}~\citep{ong2013python}. Intervals are 95\% Wilson intervals. Paired comparisons use the exact two-sided McNemar test on the same crystals.

\section{The Failure and Its Traces in the Logs}
\label{sec:audit}

\begin{table}[t]
\centering
\caption{\textbf{Audit on 1,000 crystals.} ``Any duplicate'' is the share of readable outputs with two atoms at identical coordinates. ``Reuse of \zero{}'' is the share of outputs whose second atom is at \zero{}, among those whose first atom is at \zero{}.}
\label{tab:audit}
\setlength{\tabcolsep}{3.2pt}
\small
\begin{tabular}{@{}lcccc@{}}
\toprule
Model & Calls & Readable & Any dup. & Reuse of \zero{} \\
\midrule
LLaDA-8B & 64 & 567 & 59\% & 122/440 (28\%) \\
Dream-7B & 64 & 363 & 56\% & 112/289 (39\%) \\
Dream-7B & 128 & 666 & 67\% & 322/533 (60\%) \\
\midrule
Qwen2.5-7B & AR & 999 & 4\% & 0/691 (0\%) \\
Llama-3.1-8B & AR & 981 & 11\% & 1/961 (0.1\%) \\
\midrule
Reference data & & 1000 & 0\% & 0/170 (0\%) \\
\bottomrule
\end{tabular}
\end{table}

\paragraph{The gap is large and survives matching.}
Table~\ref{tab:audit} shows duplicates in 56--67\% of readable dLLM outputs and in 4--11\% of AR outputs. Readable outputs differ between models, so we also compare the same crystals. When Dream (128 calls) and Qwen2.5 both start at \zero{}, Dream reuses it in 214 of 376 crystals and Qwen2.5 in none ($p<10^{-60}$). For LLaDA and Qwen2.5 the counts are 94 and 0 of 338 ($p<10^{-27}$).

\paragraph{More model calls do not remove it.}
On the 270 crystals that Dream writes readably at both budgets, doubling the calls from 64 to 128 raises the number with a duplicate from 152 to 190 ($p=4\times10^{-6}$). For LLaDA we have only the pilot set: 13 and 12 of 19 crystals at 64 and 128 calls, and 15 and 13 of 21 at 64 and 256 calls. That sample shows no improvement but is too small to exclude one.

\paragraph{Seeing the earlier atom is not enough.}
We align tokens to atoms and check when each repeated position was committed (Appendix~\ref{app:align}). In LLaDA, the earlier occupant was fully committed before the repeat in 86\% of 1,068 cases. In Dream this holds for 61\% (64 calls) and 48\% (128 calls). Simultaneous commitment of two atoms therefore cannot be the main cause in LLaDA. It could still matter at a finer scale, since the digits of \emph{one} position are also committed several at a time.

\begin{table}[t]
\centering
\caption{\textbf{Numbers from a prompt example reappear in the output.} Share of readable outputs that contain 0.0122, 0.2244, or 0.7634, the unusual coordinates of the trigonal example HfSeS.}
\label{tab:leak}
\small
\begin{tabular}{@{}lcc@{}}
\toprule
Source & Trigonal targets & Other targets \\
\midrule
LLaDA-8B (64) & 77/88 (88\%) & 4/479 (1\%) \\
Dream-7B (64) & 38/41 (93\%) & 6/322 (2\%) \\
Dream-7B (128) & 65/78 (83\%) & 21/588 (4\%) \\
Qwen2.5-7B & 32/143 (22\%) & 1/856 (0.1\%) \\
Llama-3.1-8B & 11/140 (8\%) & 0/841 (0\%) \\
Reference data & 0/143 (0\%) & 5/857 (0.6\%) \\
\bottomrule
\end{tabular}
\end{table}

\paragraph{The prompt leaks into the answers.}
One prompt example, HfSeS, is trigonal and has unusual coordinates. Table~\ref{tab:leak} shows that these numbers reappear in 83--93\% of trigonal dLLM outputs and never in the trigonal reference data. AR models also copy them, but much less. Any result on trigonal targets is therefore contaminated by the prompt. The other example contains an atom at \zero{}, which could feed the habit of writing \zero{}.

\section{Interventions}
\label{sec:design}

\begin{table*}[t]
\centering
\caption{\textbf{Explanations, interventions, and what each explanation predicts.} The explanations are not exclusive, so we report effect sizes and do not force a single winner.}
\label{tab:design}
\small
\begin{tabular}{@{}>{\raggedright\arraybackslash}p{0.19\textwidth}>{\raggedright\arraybackslash}p{0.42\textwidth}>{\raggedright\arraybackslash}p{0.33\textwidth}@{}}
\toprule
Explanation & Intervention & Prediction if it is the cause \\
\midrule
Copying from the context & Probe: force atom 1 to an unusual position, [0.1372,\,0.4819,\,0.7264] & Atom 2 repeats the unusual position \\
Habit of writing \zero{} & Probe: force atom 1 to \zero{} or to the unusual position & Atom 2 is at \zero{} equally often in both cases \\
Parallel or out-of-order commitment & Sequential: one token per call, left to right, otherwise the default setup. For LLaDA also each change alone: one token per call in the default order, and 12 tokens per call from left to right & Duplicates disappear \\
Leakage from the prompt & Shifted prompt: same example crystals, different origin, so different numbers and no \zero{} & Outputs follow the new numbers, and \zero{} becomes rarer \\
Long canvas & Short canvas: 240 (LLaDA) or 252 (Dream) tokens at the same number of tokens per call & Reuse becomes rarer \\
Vague prompt & Explicit prompt: states that a position can hold only one atom and lists the allowed coordinate values, as the scheduling prompt does (Section~\ref{sec:explicit}) & Duplicates become rarer \\
\bottomrule
\end{tabular}
\end{table*}

Table~\ref{tab:design} lists the explanations and how we test them. All arms use the 50 crystals of \texttt{pilot\_50} and are paired with the default decoder on the same crystals. Dream uses 128 calls here. For LLaDA we repeat the left-to-right arm with 12 tokens per call on the 150 additional crystals and the sequential arm on the first 50 of them. For Dream we repeat the sequential arm on the same 50. We added the explicit prompt after seeing the results on schedules, and pair it with the original prompt under the same decoder.

\paragraph{The probe.}
We give the model the correct header and lattice, force the first atom to a chosen position, and open the coordinates of the second atom. The model then fills these coordinates from left to right, one token per call, so every earlier token is visible (details in Appendix~\ref{app:probe}). Let $z$ be the event that atom 2 is at \zero{}. We compare
\begin{equation}
\label{eq:pull}
\Delta = \Pr(z \mid \text{atom 1 at }\zero{}) - \Pr(z \mid \text{atom 1 elsewhere}).
\end{equation}
A model that respects the rule has $\Delta<0$: it avoids the origin once it is taken. A model that ignores occupied positions has $\Delta=0$. If $\Delta>0$, the occupied position \emph{attracts} the next atom.

\paragraph{The shifted prompt.}
Moving the origin of a crystal changes all its coordinates but not the crystal. We shift YPt$_3$ by $(\tfrac12,\tfrac12,\tfrac12)$ and HfSeS by $0.0517$ along $z$. Both examples remain valid and keep their space groups, and neither has an atom at \zero{}. For this arm we add 33 trigonal crystals to reach 40, because leakage is concentrated there.

\paragraph{Reproducibility check.}
Before each run we decode three crystals with the default setup and compare them with the stored logs. All nine outputs (three per model) are identical character by character. The loop that varies the order and the number of tokens in LLaDA also reproduces three stored outputs when set to the default.

\section{Results}
\label{sec:results}

\subsection{The Probe Separates the Two dLLMs}
\label{sec:probe}

\begin{table}[t]
\centering
\caption{\textbf{Probe results} ($n=50$ crystals per cell). The second and third columns give the share of crystals whose atom 2 is at \zero{} when the origin is free or taken; $p$ compares them. The last column is the share that repeats the unusual position of atom 1. ``Base'' marks a release without instruction tuning.}
\label{tab:probe}
\setlength{\tabcolsep}{3.4pt}
\small
\begin{tabular}{@{}llcccc@{}}
\toprule
& & \multicolumn{2}{c}{Atom 2 at \zero{}} & & Repeats \\
\cmidrule(lr){3-4}
Model & Prompt & free & taken & $p$ & unusual \\
\midrule
LLaDA-8B & original & 2\% & \textbf{0\%} & 1.0 & 8\% \\
         & shifted  & 0\% & 10\% & 0.062 & 2\% \\
Dream-7B & original & 8\% & \textbf{30\%} & 0.001 & 4\% \\
         & shifted  & 8\% & 24\% & 0.008 & 4\% \\
Dream base & original & 6\% & \textbf{8\%} & 1.0 & 0\% \\
         & shifted  & 4\% & 6\% & 1.0 & 6\% \\
Qwen2.5-7B & original & 8\% & \textbf{0\%} & 0.12 & 0\% \\
           & shifted  & 6\% & 0\% & 0.25 & 0\% \\
Qwen2.5 base & original & 10\% & \textbf{4\%} & 0.25 & 0\% \\
           & shifted  & 12\% & 2\% & 0.062 & 0\% \\
\bottomrule
\end{tabular}
\end{table}

\begin{figure*}[t]
\centering
\includegraphics[width=\textwidth]{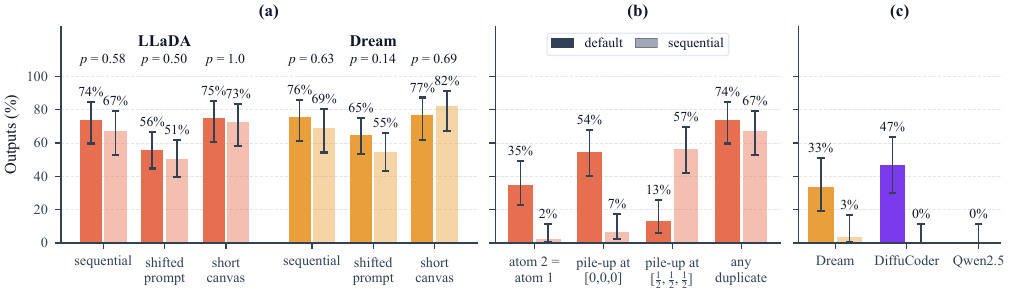}
\caption{\textbf{Sequential decoding moves duplicates on crystals and removes them on schedules.} \textbf{(a)}~Share of crystals with any duplicate, with the default decoder and with each intervention, on the same crystals. The $p$ values are exact McNemar tests. \textbf{(b)}~LLaDA on the 46 pilot crystals readable with both decoders. A pile-up means that at least two atoms share the position. \textbf{(c)}~Share of 30 schedules with a double booking. LLaDA is missing because its default outputs cannot be read, and Qwen2.5 has a single decoder. Error bars are 95\% Wilson intervals.}
\label{fig:arms}
\end{figure*}

Table~\ref{tab:probe} gives the probe results.

\paragraph{LLaDA.}
With the default decoder, LLaDA reuses \zero{} in 16 of the 42 pilot crystals that start there (broken outputs included, see Appendix~\ref{app:reader}). In the probe it never does (0 of 50, interval 0--7\%). On the 42 shared crystals the change is 16 lost and none gained ($p=3\times10^{-5}$). When it has a correct header and can commit one token at a time, LLaDA does choose another position for the second atom. The effect is weaker with the shifted prompt, where it reuses \zero{} in 5 of 50 crystals.

\paragraph{Dream.}
Dream reuses \zero{} in 22 of 37 pilot crystals by default and still in 15 of 50 in the probe. The occupied origin attracts the second atom: $\Delta=+22$ percentage points. This pull is present without any parallel commitment, so a decoder change alone cannot be the whole answer.

\paragraph{Qwen2.5 and the base releases.}
Qwen2.5 never reuses the origin, in the probe (0 of 50) or by default (0 of 39). Its base release reuses it in 2 of 50 probes, against 15 for Dream ($p=2\times10^{-4}$), and shows no pull: it writes \zero{} in 5 crystals when the origin is free ($p=0.25$). The base release of Dream, already a diffusion model but not yet instruction-tuned, shows none either: 4 crystals when the origin is taken and 3 when it is free ($p=1$; against Dream, $p=0.001$). By the readings we fixed before these runs (Appendix~\ref{app:base}), the pull appeared during instruction tuning.

\paragraph{What this rules out.}
Plain copying predicts that the unusual position is repeated. This happens in at most 8\% of cases. A pure habit predicts the same rate of \zero{} whether it is taken or free, which does not hold for Dream. The shifted prompt has no example atom at \zero{}, yet the pull in Dream remains (24\% against 8\%).

\paragraph{What it does not settle.}
The probe differs from default decoding in two ways: tokens are committed one at a time, and the header is correct. Under default decoding no pilot output of LLaDA or Dream had a fully correct header and lattice. The probe also stops after the second atom. The next arm lets each model write the whole crystal, with its own header, one token at a time.

\subsection{Sequential Decoding Moves the Failure}
\label{sec:arms}

\begin{table*}[t]
\centering
\caption{\textbf{Three interventions, paired with the default decoder.} Each cell reads default $\rightarrow$ intervention, out of the crystals with enough complete atoms in both. ``Any duplicate'' counts outputs with two atoms at identical coordinates. The last two columns count trigonal outputs that contain the coordinates specific to HfSeS in the original (old) or in the shifted prompt (new).}
\label{tab:arms}
\setlength{\tabcolsep}{5pt}
\small
\begin{tabular}{@{}llcccccc@{}}
\toprule
Model & Intervention & Atom 2 = atom 1 & $p$ & Any duplicate & $p$ & Old numbers & New numbers \\
\midrule
LLaDA-8B & Sequential & 16 $\to$ \textbf{1} of 46 & 0.0003 & 34 $\to$ \textbf{31} of 46 & 0.58 & 4 $\to$ 5 of 7 & 0 $\to$ 0 of 7 \\
 & Shifted prompt & 17 $\to$ 14 of 75 & 0.58 & 42 $\to$ 38 of 75 & 0.50 & 26 $\to$ 0 of 40 & 0 $\to$ 27 of 40 \\
 & Short canvas & 16 $\to$ 14 of 44 & 0.77 & 33 $\to$ 32 of 44 & 1.0 & 4 $\to$ 0 of 7 & 0 $\to$ 0 of 7 \\
\midrule
Dream-7B & Sequential & 24 $\to$ 21 of 45 & 0.65 & 34 $\to$ 31 of 45 & 0.63 & 4 $\to$ 0 of 7 & 0 $\to$ 0 of 7 \\
 & Shifted prompt & 34 $\to$ 35 of 71 & 1.0 & 46 $\to$ 39 of 71 & 0.14 & 31 $\to$ 0 of 40 & 0 $\to$ 32 of 40 \\
 & Short canvas & 20 $\to$ 28 of 39 & 0.008 & 30 $\to$ 32 of 39 & 0.69 & 4 $\to$ 5 of 7 & 0 $\to$ 0 of 7 \\
\midrule
Qwen2.5-7B & Shifted prompt & 0 $\to$ 0 of 83 & 1.0 & 2 $\to$ 3 of 83 & 1.0 & 9 $\to$ 0 of 40 & 0 $\to$ 10 of 40 \\
\bottomrule
\end{tabular}
\end{table*}

\begin{table*}[t]
\centering
\caption{\textbf{Where the duplicates go.} Each cell reads default $\rightarrow$ changed decoder (exact McNemar $p$), on the $n$ crystals with at least two complete atoms in both. ``Pilot'' is \texttt{pilot\_50}. A pile-up means that at least two atoms of one output share the given position. The default decoder of LLaDA commits the 12 most confident tokens per call. Sequential decoding is one token per call from left to right. The $p$ values are not corrected for multiple tests.}
\label{tab:moves}
\setlength{\tabcolsep}{2.7pt}
\small
\begin{tabular}{@{}lllcccc@{}}
\toprule
Crystals & Tokens per call, order & $n$ & Atom 2 = atom 1 & Any duplicate & Pile-up at \zero{} & Pile-up at \half{} \\
\midrule
LLaDA, pilot & 1 token, most confident first & 46 & 16 $\to$ 17 (1.0) & 34 $\to$ 27 (0.065) & 25 $\to$ 20 (0.27) & 6 $\to$ 2 (0.22) \\
 & 12 tokens, left to right & 34 & 10 $\to$ 5 (0.12) & 25 $\to$ 21 (0.29) & 19 $\to$ 8 (0.013) & 5 $\to$ 9 (0.39) \\
 & 1 token, left to right & 46 & \textbf{16 $\to$ 1} (0.0003) & 34 $\to$ 31 (0.58) & \textbf{25 $\to$ 3} ($10^{-5}$) & \textbf{6 $\to$ 26} ($4\!\times\!10^{-5}$) \\
\midrule
LLaDA, additional & 12 tokens, left to right & 101 & 36 $\to$ 20 (0.011) & 72 $\to$ 74 (0.84) & 49 $\to$ 22 ($7\!\times\!10^{-5}$) & 11 $\to$ 36 ($2\!\times\!10^{-5}$) \\
 & 1 token, left to right & 43 & \textbf{20 $\to$ 0} ($2\!\times\!10^{-6}$) & 30 $\to$ 29 (1.0) & \textbf{24 $\to$ 2} ($5\!\times\!10^{-7}$) & \textbf{3 $\to$ 23} ($2\!\times\!10^{-6}$) \\
\midrule
Dream, pilot & 1 token, left to right & 45 & 24 $\to$ 21 (0.65) & 34 $\to$ 31 (0.63) & 29 $\to$ 27 (0.84) & 1 $\to$ 2 (1.0) \\
Dream, additional & 1 token, left to right & 45 & 29 $\to$ 18 (0.013) & 33 $\to$ 32 (1.0) & 28 $\to$ 25 (0.58) & 3 $\to$ 4 (1.0) \\
\bottomrule
\end{tabular}
\end{table*}

Table~\ref{tab:arms} and Figure~\ref{fig:arms}a give the results. Of the 14 tests in the table, only the effect of sequential decoding on the second atom of LLaDA survives a Bonferroni correction (threshold 0.0036), so we treat the other small $p$ values as hints.

\paragraph{The second atom suggests a cure.}
LLaDA now writes its own header, yet its second atom repeats the first in 1 instead of 16 of 46 crystals. On the additional crystals the count falls from 20 to 0 of 43. In Dream it goes from 24 to 21 of 45 pilot crystals and from 29 to 18 of 45 additional ones ($p=0.013$). Judged by our planned measure alone, sequential decoding would fix LLaDA and help Dream.

\paragraph{The other atoms show that it is not one.}
The number of LLaDA outputs with \emph{any} duplicate barely moves: 34 to 31 of 46 pilot crystals and 30 to 29 of 43 additional ones. The same holds for Dream: 34 to 31 of 45 and 33 to 32 of 45. Written one token at a time from left to right, 35 of 50 pilot outputs contain a duplicate in LLaDA and 35 of 50 in Dream, but none in Qwen2.5 ($p<10^{-10}$ for each) and 6 in its base release ($p<10^{-8}$ for each). The base release of Dream already leaves duplicates in 36 of 50 (not planned, Appendix~\ref{app:base}), so the duplicates, unlike the pull, were there before instruction tuning. On the additional crystals the counts are 35 for LLaDA and 3 for Qwen2.5, out of 49. The rule is thus broken without any parallel commitment, with every earlier atom fully visible.

\paragraph{The duplicates move to another position.}
Table~\ref{tab:moves} and Figure~\ref{fig:arms}b show what happens in LLaDA. Pile-ups at \zero{} almost vanish, and pile-ups at \half{} appear in their place. A typical sequential output puts the first atom at \zero{}, the second at \half{}, and then keeps writing \half{}. Over all 100 sequential LLaDA outputs, an atom repeats the one just before it in 163 of 195 cases (84\%) when that atom is at \half{}, but in only 3 of 83 when it is at \zero{}. Dream has the same habit at the other position: 148 of 175 (85\%) after an atom at \zero{} in its 50 pilot outputs. On the same 100 crystals, Qwen2.5 never repeats the preceding atom (0 of 451). Atoms of one output are not independent, so we give no intervals here. Both dLLMs get stuck on a favorite position, which in LLaDA mainly depends on the decoder.

We first saw this move on the additional crystals, after the runs. We then fixed the reading (pile-ups fall at \zero{}, rise at \half{}, and the share with any duplicate stays) before we checked it on \texttt{pilot\_50}, where it holds. Outputs also differ in length, and a longer output has more chances to collide. The result does not depend on this (Appendix~\ref{app:length}).

\paragraph{Order or parallelism in LLaDA?}
Before the runs we planned to read a drop under sequential decoding as proof that parallel commitment is the cause. Sequential decoding changes two things, however: the number of tokens per call and their order. For the second atom we see no effect of the number of tokens as long as the most confident ones go first: with 12, 6, 3, and 1 tokens per call, it repeats the first in 16, 19, 21, and 17 of the same 46 crystals. Order does matter. At one token per call, going from left to right lowers the count from 19 to 1 of 50 ($p=4\times10^{-5}$). At 12 tokens per call it lowers it from 36 to 20 of 101 ($p=0.011$), and pile-ups move from \zero{} to \half{} there too. Neither change removes duplicates as a whole. One token per call with the default order comes closest (34 to 27 of 46, $p=0.065$), so parallel commitment may still contribute a part.

\paragraph{Prompt numbers are copied but do not cause reuse.}
With the shifted prompt, the old HfSeS numbers vanish from the trigonal outputs of all three models, and the new ones appear in 27 (LLaDA), 32 (Dream), and 10 (Qwen2.5) of 40. The models thus take these numbers from the prompt, not from training data. We detect no change in duplicates in either dLLM. LLaDA writes \zero{} somewhere in fewer crystals (52 to 41 of 81, $p=0.013$ without correction), so the example atom at \zero{} may add slightly to that habit.

\paragraph{A shorter canvas does not help.}
Outputs with a duplicate stay at 33 and 32 of 44 in LLaDA and at 30 and 32 of 39 in Dream. The failure is not a side effect of a long canvas.

\subsection{A Second Task: Schedules Without Double Bookings}
\label{sec:slots}

\begin{table}[t]
\centering
\caption{\textbf{Schedules} (30 per row). ``JSON'': the output parses. ``Double'': two meetings share a room and hour, read from every complete booking. ``Once'': each requested meeting appears exactly once. ``Correct'': all rules hold. In the third column, ``left'' means from left to right, and ``conf.'' means most confident first.}
\label{tab:slots}
\setlength{\tabcolsep}{3.2pt}
\small
\begin{tabular}{@{}lrlcccc@{}}
\toprule
Model & \multicolumn{2}{l}{Tokens, order} & JSON & Double & Once & Correct \\
\midrule
Dream-7B & 7 & conf. & 27 & \textbf{10} & 26 & 16 \\
 & 1 & left & 30 & \textbf{1} & 28 & 27 \\
\midrule
DiffuCoder-7B & 7 & conf. & 29 & \textbf{14} & 20 & 13 \\
 & 1 & left & 30 & \textbf{0} & 30 & 18 \\
\midrule
LLaDA-8B & 12 & conf. & 0 & n/a & 0 & 0 \\
 & 12 & left & 0 & n/a & 0 & 0 \\
 & 1 & conf. & 30 & 0 & 30 & 30 \\
 & 1 & left & 30 & 0 & 23 & 23 \\
\midrule
Qwen2.5-7B & \multicolumn{2}{l}{AR} & 29 & 0 & 29 & 29 \\
\bottomrule
\end{tabular}
\end{table}

Is the failure specific to crystals? We ask the models to give each of 6 to 8 meetings a room (out of four) and a start hour (9 to 16) so that no two meetings share both. The answer is a JSON list, and the rule can again be checked exactly (Appendix~\ref{app:slots}). Here we add a third dLLM, DiffuCoder.

\paragraph{The failure appears, and sequential decoding removes it.}
With default decoding, Dream double-books in 10 of 30 schedules and DiffuCoder in 14 of 30, against none for Qwen2.5 ($p=0.002$ and $p=0.0001$; Table~\ref{tab:slots}). One token per call from left to right lowers these counts to 1 ($p=0.012$) and 0 ($p=0.0001$). This is the opposite of the crystal result for Dream, with the same model and the same two decoders. The gain is real for Dream, whose fully correct schedules rise from 16 to 27 ($p=0.007$). For DiffuCoder they only go from 13 to 18 ($p=0.38$), because 12 of its sequential schedules use a forbidden hour.

\paragraph{LLaDA loses the format instead.}
At 12 tokens per call LLaDA breaks the JSON syntax, often with long runs of quotation marks, and never returns a parseable schedule, so its default double-booking rate cannot be measured. At one token per call it is correct in all 30 schedules with the default order and in 23 from left to right, where the other 7 leave out meetings. Here the number of tokens per call matters, and left-to-right order does not help.

\subsection{An Explicit Prompt Does Not Remove the Failure}
\label{sec:explicit}

\begin{table*}[t]
\centering
\caption{\textbf{Original versus explicit prompt, with the same decoder} (\texttt{pilot\_50}). Each cell reads original $\rightarrow$ explicit (exact McNemar $p$), on the $n$ crystals with at least two complete atoms in both. ``Equal length'' cuts both outputs of a pair to the same number of atoms. The planned test uses the sequential rows and requires $p<0.025$ in both ``Any duplicate'' and ``Equal length.'' All other cells are exploratory and not corrected for multiple tests.}
\label{tab:explicit}
\setlength{\tabcolsep}{3pt}
\small
\begin{tabular}{@{}llcccccc@{}}
\toprule
Model & Decoder & $n$ & Any duplicate & Equal length & Atom 2 = atom 1 & Pile-up at \zero{} & Pile-up at \half{} \\
\midrule
LLaDA-8B & Sequential & 50 & 35 $\to$ 29 (0.11) & 35 $\to$ 27 (0.021) & 1 $\to$ 10 (0.004) & 3 $\to$ 18 ($6\!\times\!10^{-5}$) & 29 $\to$ 5 ($8\!\times\!10^{-7}$) \\
 & Default & 45 & 34 $\to$ 35 (1.0) & 33 $\to$ 33 (1.0) & 16 $\to$ 13 (0.51) & 25 $\to$ 26 (1.0) & 6 $\to$ 3 (0.25) \\
\midrule
Dream-7B & Sequential & 50 & 35 $\to$ 23 (0.036) & 35 $\to$ 18 (0.0015) & 24 $\to$ 0 ($10^{-7}$) & 30 $\to$ 14 (0.0015) & 2 $\to$ 11 (0.022) \\
 & Default & 43 & 33 $\to$ 15 ($4\!\times\!10^{-5}$) & 31 $\to$ 14 ($8\!\times\!10^{-5}$) & 23 $\to$ 8 (0.003) & 28 $\to$ 11 ($2\!\times\!10^{-4}$) & 1 $\to$ 0 (1.0) \\
\midrule
Qwen2.5-7B & AR & 50 & 0 $\to$ 0 (1.0) & 0 $\to$ 0 (1.0) & 0 $\to$ 0 (1.0) & 0 $\to$ 0 (1.0) & 0 $\to$ 0 (1.0) \\
\bottomrule
\end{tabular}
\end{table*}

The scheduling prompt states its rule exactly and lists every allowed room and hour. The crystal prompt only asks for a minimum distance. We therefore add both to the crystal prompt: the rule that a position can hold only one atom, and the allowed values 0, 0.25, 0.5, and 0.75 for each coordinate (Appendix~\ref{app:prompt}). They give 64 positions for at most 20 atoms, so the rule can always be met.

\paragraph{The planned test does not show an improvement.}
Before the runs we fixed one reading per dLLM. With sequential decoding, the number of outputs with any duplicate had to fall at $p<0.025$, both as written and at equal length. Neither model meets both conditions (Table~\ref{tab:explicit}). Both move in the expected direction, so with 50 crystals we cannot exclude a moderate effect. But the failure remains: 29 of 50 LLaDA outputs and 23 of 50 Dream outputs still contain a duplicate, against none for Qwen2.5. The models do read the list: 958 of 961 dLLM atoms use only allowed values. They follow the list but not the rule.

\paragraph{The duplicates move again.}
The remaining comparisons were not planned. In LLaDA, pile-ups return from \half{} to \zero{}. In Dream they move partly the other way, and its second atom no longer repeats the first in any output (24 to 0 of 50), although 23 outputs still contain a duplicate. A check of the second atom would again have reported a cure. The largest drop in duplicates is in Dream with its default decoder, from 33 to 15 of 43 outputs ($p=4\times10^{-5}$). LLaDA does not change there. With the explicit prompt, going from default to sequential decoding lowers the count in LLaDA from 38 to 27 of 48 ($p=0.003$). In Dream it goes from 15 to 22 of 47 ($p=0.23$), but from 15 to 4 at equal length ($p=0.007$), because its sequential outputs are longer (6.2 and 3.3 atoms). These effects need a new test.

\paragraph{Why do the tasks differ?}
We still do not know. The wording of the prompt may explain a part. Another difference is that a simple habit, such as taking the next hour, satisfies the rule on schedules. We have not tested this.

\section{Fixing the Symptom Is Not Fixing the Crystal}
\label{sec:fix}

\begin{table}[t]
\centering
\caption{\textbf{Two ways to remove duplicates} (1,000 crystals). PHU changes the decoder. Repair moves colliding atoms afterward and never calls the model. ``Size + sym.'' counts valid outputs that also have the reference number of atoms and the requested space group. $p$ compares the valid counts of PHU and Repair.}
\label{tab:fix}
\setlength{\tabcolsep}{3.6pt}
\small
\begin{tabular}{@{}llccc@{}}
\toprule
Model & Decoder & Valid & Size + sym. & $p$ \\
\midrule
LLaDA-8B (64) & Default & 74 & 11 & \\
 & PHU & 169 & 11 & \\
 & Repair & 125 & 11 & $1\times10^{-5}$ \\
\midrule
Dream-7B (64) & Default & 27 & 3 & \\
 & PHU & 72 & 6 & \\
 & Repair & 51 & 3 & 0.033 \\
\midrule
Dream-7B (128) & Default & 61 & 8 & \\
 & PHU & 148 & 9 & \\
 & Repair & 146 & 8 & 0.93 \\
\midrule
Qwen2.5-7B & Default & 444 & 22 & \\
Llama-3.1-8B & Default & 564 & 16 & \\
\bottomrule
\end{tabular}
\end{table}

A natural reaction is to forbid the failure. We tested such a decoder, Physics-Hierarchy Unmasking (PHU). It writes the known header first, prefers to finish the lattice before the atoms, and re-masks the digits of an atom that collides with an earlier one (Appendix~\ref{app:phu}). We compare it with a repair script that takes the default output and moves each colliding atom to the emptiest point of a coarse grid.

Table~\ref{tab:fix} leads to two conclusions. First, PHU more than doubles the number of valid crystals, but the repair script recovers a large part of this gain without a single model call, and nearly all of it for Dream with 128 calls. A decoding method for this problem should be compared with such a baseline. Second, the number of outputs with the right size and symmetry hardly moves: 11 to 11, 3 to 6, and 8 to 9 out of 1,000. Valid dLLM crystals have about three atoms on average. Passing the checks mostly means that a small, simple cell no longer collides with itself.

The AR models have the same weakness in a milder form: 444 and 564 valid outputs contain only 22 and 16 of the right size and symmetry. Passing a rule can also hide errors in data extraction: forced to repair solar-cell records that break a physical rule, two LLMs made 85--91\% of them pass with values that contradict the source article~\citepalias{nguyen2026physics}. We therefore do not use validity as evidence that a model understands crystals, and use the task here only as an exact test of the ``never reuse'' rule.

\section{Related Work}
\label{sec:related}

Prior work improves dLLM decoders or studies converted models where they succeed. We ask where one failure comes from, changing one factor at a time and testing the AR model that Dream started from.

\paragraph{From AR to diffusion models.}
\citet{gong2025scaling} study how to turn an AR model into a dLLM, the route that Dream took~\citep{ye2025dream}. \citet{kong2026mechanism} compare the pretrained Qwen2.5-7B with the base release of Dream and find that the inner computation changes most on tasks with a global constraint. They analyze only examples that both models solve. We study a rule that the pretrained model mostly keeps and Dream often breaks.

\paragraph{What parallel decoding loses.}
\citet{kim2025train} study how token order affects masked diffusion. \citet{kim2026dapd} avoid committing strongly dependent tokens together. In concurrent work, \citet{li2026coordination} split the loss of parallel decoding into a coordination gap and a conditioning gap, and show that only the second can remain under greedy decoding. Both gaps are measured against the \emph{same model} decoded sequentially, so they show what a better decoder could recover. On crystals, the duplicates survive sequential decoding in both dLLMs, so most of this failure lies outside them. On schedules, most of the failure is recoverable.

\paragraph{Repetition and lasting errors in dLLMs.}
\citet{fan2026lost} show in concurrent work that repetition and early stopping grow with the canvas length, which motivated our short-canvas arm. Our failure does not shrink with the canvas, so it appears to be a different one. \citet{zhao2026cota} trace repeated adjacent tokens in multimodal dLLMs to approximate caching. We use no cache, and our repeats are whole positions, not single tokens. On Sudoku, \citet{oh2026regenerate} mask a wrong digit, let the model predict it again, and mostly get the same digit back, because the text around it still supports the mistake, much like the pull in Dream.

\paragraph{Decoders and rules for dLLMs.}
Block diffusion~\citep{arriola2025block}, re-masking~\citep{wang2025remasking}, confidence-aware parallel decoding~\citep{wu2025fastdllm}, and first-hitting sampling~\citep{zheng2025masked} change how a canvas is filled. We ask which part of a failure such changes can reach. \citet{gong2025diffucoder} measure how close the default order of dLLMs is to left to right; we set the order and measure its effect on a rule. \citet{su2026constraints} build rules such as ``all values differ'' into the decoder, so that every output satisfies them. This guarantees the rule but does not explain why the model proposes a taken value, which is our question.

\paragraph{Language models for crystals.}
AR models generate crystals as text after training on crystal files~\citep{antunes2024crystal} or fine-tuning a general model~\citep{gruver2024finetuned,xu2025plaid}, and specialized diffusion and flow models work directly on lattices and coordinates~\citep{xie2022crystal,jiao2023crystal,miller2024flowmm,zeni2025mattergen}. \citet{lv2025atomworld} test how well general models edit structures. We do not compete with these generators: untrained prompting exposes how the decoder and the model behave.

\section{Limitations and Conclusion}
\label{sec:conclusion}

\paragraph{Limitations.}
The interventions cover 50 crystals, or up to 100 for Dream and 200 for LLaDA, so moderate effects may be missed. The explicit prompt adds both the rule and the values, so we cannot separate their effects. We do not know why the two tasks differ, so we cannot predict a third. The scheduling task has only 30 instances per arm, LLaDA cannot be scored there with its default decoder, and DiffuCoder could not be tested on crystals. Converting Qwen2.5 into Dream changed the training objective and the data together, so we cannot say which caused the duplicates. The logs mix two GPU types (Appendix~\ref{app:reader}). The original prompt leaks numbers into trigonal outputs, which affects the audit.

\paragraph{Conclusion.}Two dLLMs reuse occupied positions in most of their crystal outputs, while AR models rarely do. Writing one token at a time does not solve this. Dream keeps piling atoms at the origin, and LLaDA piles them at \half{} instead. On schedules, it removes almost all violations. An explicit prompt does not do the same for crystals. A claimed fix should be tested on the whole output, not only where the failure can first occur. Parallel decoding should not be blamed before sequential decoding is tested.

\section*{Impact Statement}
This paper studies a failure of diffusion language models and warns that simple validity checks can hide it. We expect the main effect to be more careful evaluation of generated scientific data. We see no specific risk beyond those common to work on language models.

\section*{AI Disclosure Statement}
Generative AI assistants were used to search the literature, propose and design experiments, write code for inference and analysis, analyze logs, and draft text. The author reviewed the results and takes full responsibility for the content.

\bibliographystyle{icml2027}
\bibliography{references}

\clearpage
\appendix

\section{Prompt and Shifted Prompt}
\label{app:prompt}
The system message asks for a conventional unit cell with at most 20 atoms, lists the lattice rules of each crystal system, requires the atom ratios to match the formula and a minimum distance above 0.5\,\AA{}, and asks for one raw JSON object. Table~\ref{tab:prompt} lists the coordinates in the two examples before and after the shift of origin. We checked with \texttt{pymatgen} that each shifted example matches the original structure and keeps its space group (221 and 156).

\begin{table}[h]
\centering
\caption{Example coordinates in the original and shifted prompt.}
\label{tab:prompt}
\setlength{\tabcolsep}{3pt}
\small
\begin{tabular}{@{}llll@{}}
\toprule
Crystal & Atom & Original & Shifted \\
\midrule
YPt$_3$ & Pt & 0.0, 0.5, 0.5 & 0.5, 0.0, 0.0 \\
 & Pt & 0.5, 0.0, 0.5 & 0.0, 0.5, 0.0 \\
 & Pt & 0.5, 0.5, 0.0 & 0.0, 0.0, 0.5 \\
 & Y & 0.0, 0.0, 0.0 & 0.5, 0.5, 0.5 \\
HfSeS & Hf & 0.0, 0.0, 0.0122 & 0.0, 0.0, 0.0639 \\
 & S & 0.3333, 0.6667, 0.2244 & 0.3333, 0.6667, 0.2761 \\
 & Se & 0.6667, 0.3333, 0.7634 & 0.6667, 0.3333, 0.8151 \\
\bottomrule
\end{tabular}
\end{table}

The shifted prompt contains [0.5,\,0.5,\,0.5], a position that is common in crystals. In the probe with the shifted prompt and atom 1 at \zero{}, atom 2 often takes one of the example positions (43 of 50 for LLaDA, 30 for Dream, 22 for Qwen2.5). We do not read this as copying, because the same choice is plausible without the examples. Only the unusual HfSeS numbers are used as evidence of leakage.

\textbf{Explicit prompt.} The system message gains the rule ``A position can hold only one atom, so no two sites may have the same coords.'' The line ``allowed values for x, y and z: 0.0, 0.25, 0.5, 0.75'' is added to the question. The YPt$_3$ example shows the same line. The HfSeS example lists its own values instead, because an example must follow its own list. Nothing else changes. No output with this prompt contains the unusual HfSeS numbers.

\section{Two Ways of Reading an Output}
\label{app:reader}
Table~\ref{tab:audit} uses only outputs whose JSON parses in full. Table~\ref{tab:reader} repeats the audit with every output with at least two complete atoms, even if it is cut off or malformed. The gap between dLLMs and AR models remains. LLaDA changes most, because its broken outputs are longer than its readable ones (10.9 against 4.5 atoms on average) and contain a duplicate more often (79\% against 59\%). The comparisons with the probe, Table~\ref{tab:arms} and Figure~\ref{fig:arms} use this second reader.

Judging by run time, the audit logs come from two GPU types. The 50 pilot crystals ran at the speed of the intervention GPU, but most of the 33 added trigonal crystals did not, so the shifted-prompt rows of Table~\ref{tab:arms} mix the two.

\begin{table}[h]
\centering
\caption{The audit of Table~\ref{tab:audit} with broken outputs included.}
\label{tab:reader}
\setlength{\tabcolsep}{3.6pt}
\small
\begin{tabular}{@{}lccc@{}}
\toprule
Model & Outputs & Any dup. & Reuse of \zero{} \\
\midrule
LLaDA-8B (64) & 938 & 67\% & 310/780 (40\%) \\
Dream-7B (64) & 730 & 55\% & 230/566 (41\%) \\
Dream-7B (128) & 896 & 66\% & 419/691 (61\%) \\
Qwen2.5-7B & 993 & 3\% & 0/692 (0\%) \\
Llama-3.1-8B & 993 & 12\% & 3/979 (0.3\%) \\
\bottomrule
\end{tabular}
\end{table}

\begin{table*}[t]
\centering
\caption{\textbf{The main comparisons with equal atom counts.} Each cell reads default $\rightarrow$ changed decoder (exact McNemar $p$), after cutting both outputs of a pair to the same number of atoms. ``Pilot'' is \texttt{pilot\_50}.}
\label{tab:length}
\setlength{\tabcolsep}{6pt}
\small
\begin{tabular}{@{}llcccc@{}}
\toprule
Crystals & Change & $n$ & Any duplicate & Pile-up at \zero{} & Pile-up at \half{} \\
\midrule
LLaDA, pilot & 1 token, left to right & 46 & 32 $\to$ 29 (0.58) & 24 $\to$ 3 ($2\!\times\!10^{-5}$) & 5 $\to$ 25 ($10^{-5}$) \\
 & 1 token, most confident first & 46 & 34 $\to$ 25 (0.022) & 25 $\to$ 19 (0.15) & 6 $\to$ 2 (0.22) \\
 & Short canvas & 44 & 32 $\to$ 24 (0.077) & 24 $\to$ 20 (0.39) & 6 $\to$ 0 (0.031) \\
\midrule
LLaDA, additional & 1 token, left to right & 43 & 30 $\to$ 26 (0.34) & 23 $\to$ 2 ($10^{-6}$) & 3 $\to$ 21 ($8\!\times\!10^{-6}$) \\
 & 12 tokens, left to right & 101 & 68 $\to$ 72 (0.57) & 47 $\to$ 22 ($2\!\times\!10^{-4}$) & 9 $\to$ 35 ($6\!\times\!10^{-6}$) \\
\midrule
Dream, pilot & 1 token, left to right & 45 & 34 $\to$ 29 (0.33) & 29 $\to$ 25 (0.54) & 1 $\to$ 1 (1.0) \\
\bottomrule
\end{tabular}
\end{table*}

\section{Probe Details}
\label{app:probe}
The forced prefix contains the reference formula, space-group number, crystal system, and lattice, the first atom with its forced position, and the element of the second atom followed by an opening bracket. The rest of the canvas is masked and keeps its default length. At each step we run the model once, take the most likely token at the leftmost masked position, and stop at the closing bracket or after 28 tokens. We verify for each tokenizer that the prefix is tokenized identically with and without the coordinates that follow. Every probed output could be parsed. Qwen2.5 receives the same prefix as text. The sequential arm uses the same loop without a forced prefix and stops at the end-of-text token or after 300 tokens. The other two LLaDA arms, and the default decoder on the additional crystals, use the block decoder of LLaDA with a chosen order and number of tokens per call. They stop after the first block with an end-of-text token or after six blocks (288 tokens).

\section{Base Releases and Repetition Penalty}
\label{app:base}
We added two runs after all other experiments: Qwen2.5 first, then Dream. The first run had two reasons. The instruction-tuned release of Qwen2.5 is not the model Dream started from, and we had overlooked that its published generation settings include a repetition penalty of 1.05, which lowers the score of every token already in the context.

\textbf{Penalty.} All ten digits, the decimal point, and the comma occur in every pilot prompt, so the penalty should affect them alike. The run agrees. Without the penalty, 49 of 50 pilot outputs are identical to the stored ones character by character, and the other one starts with a different element. None contains a duplicate, and all 200 probe answers give the same coordinates. We did not repeat the audit, the shifted and explicit prompts, or the schedules without the penalty.

\textbf{Base release of Qwen2.5.} It receives the same chat prompt as the other models and has no penalty. It stops at an end-of-turn or end-of-text token or after 600 tokens. Only 8 of 50 outputs stop by themselves; the others go on writing after the crystal, so we read the first complete JSON object. All 50 can be read. At equal length, they contain a duplicate in 6 crystals against 33 for Dream, and in 4 against 32 for LLaDA, both decoded sequentially ($p<10^{-7}$ for each).

\textbf{Readings fixed before the first run.} The control holds if Qwen2.5 without the penalty has fewer cases than Dream at $p<0.025$, both in the probe (0 against 15 of 50, $p=6\times10^{-5}$) and in sequential full outputs (0 against 35 of 50, $p<10^{-10}$). The pull is already present in the base release if atom 2 is at \zero{} more often when the origin is taken than when it is free, at $p<0.025$. It appeared later if this fails and the base release has fewer cases than Dream at $p<0.025$. The second reading applies. With the shifted prompt (not planned), the counts are 1 (taken) and 6 (free) of 50, against 12 (taken) for Dream ($p=0.001$).

\textbf{Base release of Dream.} The second run asks at which step the pull appeared. Dream was made from Qwen2.5 in two steps: conversion into a diffusion model, which gives the base release, and instruction tuning. The base release receives the same prompts, probe, and sequential decoder as Dream. Before the run we repeated 12 probes of Dream, and all matched the stored answers. We fixed two readings in advance. The pull came with the conversion if the base release shows it and has more cases than the base release of Qwen2.5. It came with instruction tuning if the base release does not show it and has fewer cases than Dream. Both use $p<0.025$. The second reading applies: atom 2 is at \zero{} in 4 (taken) and 3 (free) of 50 crystals ($p=1$), against 15 (taken) for Dream ($p=0.001$). With the shifted prompt, the counts are 3 and 2, against 12 ($p=0.004$).

\textbf{Two dLLMs converted from Qwen2.5-Coder.} The base releases of Dream-Coder~\citep{xie2025dreamcoder} and DiffuCoder~\citep{gong2025diffucoder} show no pull either, with 2 (taken) and 2 (free) of 50 crystals and with 0 and 0. Their starting point, the base release of Qwen2.5-Coder~\citep{hui2024qwen25coder}, has 1 and 4. We ran these three models only on the probe with the original prompt. They receive the chat template of Dream, because the base release of DiffuCoder has none.

\textbf{Full outputs of the base release of Dream (not planned).} These outputs were meant for reference only, so we fixed no reading. With sequential decoding, 36 of 50 contain a duplicate, against 6 for the base release of Qwen2.5 and 35 for Dream. At equal length the counts are 31 against 4 and 35 against 34. Both differences from Qwen2.5 have $p<10^{-7}$, and both differences from Dream have $p=1$.

\section{Outputs of Equal Length}
\label{app:length}
The arms produce outputs of different lengths, and the stored default outputs of \texttt{pilot\_50} use the full canvas while most new arms stop earlier. A longer output has more chances to contain a duplicate. Table~\ref{tab:length} repeats the main comparisons after cutting both outputs of each pair to the atom count of the shorter one. The move from \zero{} to \half{} remains, and sequential decoding still leaves most duplicates. One token per call in the default order now lowers the share with any duplicate at $p=0.022$, which supports the hint in Section~\ref{sec:arms} that parallel commitment contributes a part. Against Qwen2.5, sequential decoding gives 33 and 0 of 50 (LLaDA, pilot), 35 and 0 of 49 (LLaDA, additional), and 33 and 0 of 50 (Dream). On the additional crystals, Dream goes from 32 to 24 of 45 outputs with a duplicate ($p=0.096$).

\section{Scheduling Task and DiffuCoder}
\label{app:slots}
\textbf{Task.} Each of the 30 instances draws 6, 7, or 8 meeting names at random from a list of 24 and uses one of three sets of four room names. The system message states that a room can hold only one meeting at a time, that no two meetings may have both the same room and the same hour, and that every meeting must be booked exactly once. One solved example with other rooms and meetings follows, and then the question, which lists the rooms, the hours 9 to 16, and the meetings. The decoders are those of the crystal task.

\textbf{DiffuCoder on crystals.} We ran DiffuCoder with the canvas of Dream (896 tokens, 7 tokens per call). On schedules, 59 of its 60 outputs parse. On crystals, only 10 of 50 default outputs and none of 50 sequential outputs contain two complete atoms; most break off in the middle of the JSON. After seeing this we tried a canvas of 252 tokens, close to the 256 in its model card, and decided in advance to continue only if at least 3 of the first 5 crystals could be read. Two could; the others contained endless zeros or broken syntax. We therefore report no crystal result.

\section{Order of Commitment}
\label{app:align}
The logs store the step at which each token was committed, but not its atom. We fit the token count of an output as a linear function of its number of atoms and digits (mean error 0.9 tokens for LLaDA and 1.3--1.4 for Dream) and count back from the end of the output to locate each atom. A repeat counts as ``after'' if all located coordinate tokens of the first occupant were committed in earlier steps than those of the repeat. Two positions count as equal if each coordinate differs by at most 0.01, with periodicity. So the percentages in Section~\ref{sec:audit} are approximate.

\section{PHU as Implemented}
\label{app:phu}
\textbf{Header.} The formula, the space-group number, the crystal system, and the opening of the lattice are written before decoding.

\textbf{Order.} The confidence of each masked position is reduced by $\lambda\,\phi$, where $\phi$ grows from 0 to 1 from left to right (over the block for LLaDA, over the first 256 tokens for Dream). While the lattice is open, $\lambda=0.85$ for LLaDA and $0.30$ for Dream; afterward, $\lambda=0.20$ for both. End-of-text tokens predicted with confidence of at least 0.90 are exempt.

\textbf{Collisions.} A later atom collides if all three coordinates are within 0.05 of an earlier atom, taking periodicity into account. The first decimal digits of its coordinates inside the active block are masked again, and digits that would collide are forbidden along one axis ($z$ if available). LLaDA gets at most two retries per block, and Dream six in total.

\textbf{Repair script.} In order, each atom within 0.5\,\AA{} of an earlier one is moved to the point of the grid $\{0,\tfrac14,\tfrac12,\tfrac34\}^3$ farthest from all earlier atoms.

\end{document}